\documentclass[11pt,a4paper]{article}
\usepackage[margin=1in]{geometry}
\usepackage{amsmath,amssymb,bm,booktabs,array}
\usepackage[authoryear,round]{natbib}
\usepackage[hidelinks]{hyperref}

\newcommand{\R}{\mathbb{R}}
\newcommand{\norm}[1]{\left\lVert #1\right\rVert_2}
\title{Gram Matrix Acceleration of Boosting-Based Temporal Response Function Estimation in Eelbrain}
\author{Xiao Shao\\McMaster University}
\date{\today}
\begin{document}
\maketitle
\begin{abstract}
Temporal response functions (TRFs) model the relationship between time-varying predictors and neural responses across different time delays. In Eelbrain, TRFs can be estimated using boosting, which repeatedly evaluates small changes to individual coefficients. This process becomes computationally expensive when long recordings and many neural response locations are analyzed. We present a Gram matrix formulation of L2 boosting that reduces the computational cost of each iteration from $O(TP)$ to $O(P)$, where $T$ is the number of time samples and $P=DL$ is the number of TRF coefficients for $D$ predictor channels with $L$ lags each. The method precomputes inner products between lagged predictors and incrementally updates their inner products with the residual. These predictor-dependent matrices can be shared across neural targets. We adapt the formulation to Eelbrain's segment-specific convolution, cross-validation and stopping procedures. In 768 paired source-space MEG fits, 97.7\% of the coefficient arrays were numerically identical, the largest absolute coefficient difference among non-failed fits was $1.73\times10^{-18}$. In single-threaded benchmarks, Gram matrix-based fitting was slower for one vertex (38.4~s versus 7.7~s) because of precomputation. For 3,801 vertices in the cortical regions selected by 
Eelbrain's ftp parcellation, sharing the matrices reduced fitting time to 257.6~s, including precomputation, making Gram matrix-based boosting approximately 144 times faster 
than the conventional solver (estimated at 10.3~h). These results show that Gram matrix-based L2 boosting can substantially reduce fitting time in large-scale TRF analyses while retaining numerical agreement with the original solver in the tested settings.
\end{abstract}

\section{Introduction}
\subsection{Computational models and neural alignment}
To understand how the human brain processes speech, researchers have developed computational models that describe how listeners transform an acoustic signal into representations of speech sounds, words, and meaning. 
Early approaches include the Cohort model \citep{marslen1978processing}, which describes the incremental identification of words from competing lexical candidates, and TRACE \citep{mcclelland1986trace}, which models interactions between acoustic features, phonemes and words. 
Shortlist B \citep{norris2008shortlist} describes spoken word recognition as Bayesian inference over lexical candidates. 
More recent models use recurrent neural networks (RNNs) to learn speech recognition from acoustic input, including EARSHOT \citep{magnuson2020earshot} and the neurocomputational models investigated by \citet{brodbeck2025recurrent}. 
These models provide different accounts of the computations underlying human speech recognition.

One way to evaluate a speech model is to measure its recognition accuracy or compare its behavior with human behavioral data. 
However, models with similar recognition accuracy can form different internal representations. 
Neural recordings provide additional evidence with which to evaluate these representations. 
In this approach, a computational model and a human listener receive the same speech stimulus. Model activity is recorded during computation, while neural activity is measured using electroencephalography (EEG) or magnetoencephalography (MEG). A regression model then relates variables derived from the speech model to the measured neural responses. \citet{brodbeck2022parallel} used this approach to compare predictions from local and global linguistic contexts during continuous speech perception. \citet{brodbeck2025recurrent} related the internal activity of RNNs to MEG responses to study how different model representations and architectures account for neural activity.

The time-dependent variables used to predict neural responses are called predictors. They can represent acoustic properties such as the speech envelope or a spectrogram, linguistic events such as phoneme and word onsets, or quantities derived from computational models, such as phoneme surprisal and hidden unit activity \citep{crosse2016multivariate,brodbeck2022parallel,brodbeck2023eelbrain,brodbeck2025recurrent}. A neural linking hypothesis specifies which aspect of a computational model is expected to be related to measured neural activity. 
To illustrate this idea, suppose an RNN produces a hidden state vector $\bm z_t=[z_{t,1},\ldots,z_{t,H}]^\top\in\R^{H\times1}$ at sample $t$, where $H$ is the number of hidden units. Following \citet{brodbeck2025recurrent}, one can define a magnitude predictor $x_{\mathrm{mag}}(t)$ and a change predictor $x_{\mathrm{change}}(t)$. In discrete time, with sampling interval $\Delta t$, these can be expressed as
\begin{align}
 x_{\mathrm{mag}}(t)&=\sum_{i=1}^{H}|z_{t,i}|,\\
 x_{\mathrm{change}}(t)&=\sum_{i=1}^{H}\max\left(0,\frac{|z_{t,i}|-|z_{t-1,i}|}{\Delta t}\right).
\end{align}
The first sums the absolute values of all hidden units. The second first calculates the change in the absolute value of each hidden unit between two consecutive samples. If the absolute value increases, the increase contributes to the predictor. 
If it decreases or remains unchanged, its contribution is zero. The contributions are then summed across hidden units. At a fixed sampling rate, omitting the constant factor $1/\Delta t$ gives the corresponding change per sample. The change predictor requires a defined initial state or a defined treatment of the first sample. Neither quantity is assumed to be directly measured by MEG. All predictors must be aligned with the neural recording on a common time grid. For $T$ samples, each scalar predictor is a column vector of dimension $T\times1$.

A model-derived predictor may be correlated with basic acoustic or linguistic properties of the speech. To examine its additional predictive contribution, we can compare two regression models \citep{brodbeck2023eelbrain,brodbeck2025recurrent}. Let $\bm X_{\mathrm{base}}\in\R^{T\times D_b}$ contain $D_b$ baseline predictor channels, and let $\bm X_{\mathrm{model}}\in\R^{T\times D_m}$ contain $D_m$ model-derived channels. The full predictor matrix is
\begin{equation}
 \bm X_{\mathrm{full}}=[\bm X_{\mathrm{base}}\;\;\bm X_{\mathrm{model}}]\in\R^{T\times(D_b+D_m)}.
\end{equation}
Separate regression models are fitted to the baseline and full predictor sets. Their predictive performance is measured on the same held-out neural data using the same evaluation metric. 
Let $S_{\mathrm{base}}$ and $S_{\mathrm{full}}$ denote the predictive performance scores of the baseline and full models, respectively. 
Assuming that higher scores indicate better prediction, the additional predictive contribution of the 
model-derived predictors is quantified as
\begin{equation}
	\Delta S = S_{\mathrm{full}} - S_{\mathrm{base}}.
\end{equation}
An improvement indicates that the additional predictors contain information useful for predicting neural responses beyond the specified baseline. 
It does not establish that the computational model and the brain use identical internal mechanisms.

\subsection{Temporal response functions}
Consider a single predictor $x(t)$ and a measured response $y(t)$ at one MEG source vertex. Let $t\in\{0,1,\ldots,T-1\}$ denote the integer sample index, where $T$ is the number of samples. A simple linear regression without an intercept predicts the neural response as $\hat y(t)=w x(t)$, where $\hat y(t)$ is the predicted response and $w$ is a scalar coefficient. This model relates the two signals at the same sample. However, neural responses to speech unfold over time. A change in a speech predictor may be associated with neural activity at several later time points, and responses associated with successive stimulus events may overlap \citep{crosse2016multivariate,brodbeck2022parallel,brodbeck2023eelbrain}.

A temporal response function (TRF) models this relationship by assigning a coefficient to each time lag. The model assumes a linear relationship between the lagged predictors and the predicted response, so contributions from different lags can be added. It also assumes time invariance: the same coefficients are used throughout the modeled interval. These are assumptions of the regression linking predictors to neural responses, not assumptions that the speech model or the brain itself is linear or time invariant.

Let $f_s$ be the sampling frequency in samples per second (Hz), and let $\Delta t=1/f_s$ be the time interval between consecutive samples, in seconds. If $\ell$ is an integer lag measured in samples, the corresponding physical delay is $\tau_\ell=\ell\Delta t=\ell/f_s$ seconds. For example, at $f_s=100$ Hz, consecutive samples are 10 ms apart. A lag of 20 samples therefore corresponds to $20\times10=200$ ms. Let $\mathcal L$ denote the set of lag indices and $h(\ell)$ the coefficient at lag $\ell$. The predicted response at sample $t$ is
\begin{equation}\label{eq:singletrf}
 \hat y(t)=\sum_{\ell\in\mathcal L} h(\ell)x(t-\ell).
\end{equation}
A positive lag relates an earlier predictor sample to the current response. For example, $h(20)$ at 100 Hz describes the fitted contribution of $x(t-20)$ to $\hat y(t)$, conditional on the other terms of the model.

With $D$ predictors, let $x_d(t)$ denote predictor $d$, $\mathcal L_d$ its set of lags, and $h_d(\ell)$ its TRF coefficient at lag $\ell$. The multivariate TRF (mTRF) model is
\begin{equation}\label{eq:mtrf}
 y(t)=\underbrace{\sum_{d=1}^{D}\sum_{\ell\in\mathcal L_d} h_d(\ell)x_d(t-\ell)}_{\hat y(t)}+\varepsilon(t),
\end{equation}
where $\hat y(t)$ is the predicted neural response and $\varepsilon(t)=y(t)-\hat y(t)$ is the unexplained part of the measured response. A fixed TRF describes a time-invariant approximation and cannot by itself identify changes in the response function across contexts. Predictor values outside the boundaries of a recorded segment are defined by a padding convention, discussed in Section~\ref{sec:eelbrain}.

\subsection{Estimating TRFs: ridge regression and boosting}
TRF estimation requires finding coefficients that predict the measured neural data while avoiding overfitting \citep{crosse2016multivariate,david2007estimating,brodbeck2023eelbrain}. The number of coefficients grows with the number of predictors and lags, and neighboring lagged predictors are often correlated. Regularization helps control the resulting estimation problem.

Let $\bm y\in\R^{T\times1}$ denote the measured neural response and $\bm A\in\R^{T\times P}$ the lagged design matrix, whose columns are time-shifted predictor signals. Let $\bm h\in\R^{P\times1}$ contain their corresponding TRF coefficients. If each of $D$ predictors has $L$ lags, there are $P=DL$ coefficients. 
For different lag windows, $P=\sum_{d=1}^{D}|\mathcal L_d|$. The predicted response is $\hat{\bm y}=\bm A\bm h$. Section~\ref{sec:general} illustrates how these matrices are constructed.

Ridge regression \citep{hoerl1970ridge,crosse2016multivariate} estimates the coefficients by minimizing the squared prediction error together with a penalty on the coefficients:
\begin{equation}
 \hat{\bm h}_{\mathrm{ridge}}=\arg\min_{\bm h}\left(\norm{\bm y-\bm A\bm h}^2+\lambda\norm{\bm h}^2\right),
\end{equation}
where $\lambda\geq0$ controls the strength of regularization.

Boosting provides an alternative approach to TRF estimation \citep{david2007estimating,brodbeck2023eelbrain}. Rather than solving directly for all coefficients, the form of boosting considered here starts with a zero coefficient vector and repeatedly adjusts one coefficient by a small fixed step. To explain the procedure, we first consider a single training design and squared L2 error. At iteration $k$, let $\bm h^{(k)}\in\R^{P\times1}$ denote the current coefficients. 
Let $A_{t,j}$ denote the entry of the lagged design matrix corresponding to time sample $t$ and coefficient $j$, where $t\in\{0,\ldots,T-1\}$ and $j\in\{1,\ldots,P\}$.
The initialization and training error are
\begin{align}
	\bm h^{(0)} &= \bm 0,\\
	E(\bm h^{(k)})
	&= \norm{\bm y-\bm A\bm h^{(k)}}^2\\
	&= \sum_{t=0}^{T-1}
	\left(y(t)-\sum_{j=1}^{P}A_{t,j}h_j^{(k)}\right)^2.
\end{align}
Let $\delta>0$ denote the step size, and let $\bm e_j\in\R^{P\times1}$ be the unit vector whose $j$th element is one and whose other elements are zero. For example, if $P=3$, then $\bm e_2=[0,1,0]^\top$. Adding $\delta\bm e_2$ changes only the second coefficient. For each active coefficient $j$, boosting considers the candidate coefficient vectors $\bm h_j^{(k,+)}$ and $\bm h_j^{(k,-)}$:
\begin{align}
 \bm h_j^{(k,+)}&=\bm h^{(k)}+\delta\bm e_j,\\
 \bm h_j^{(k,-)}&=\bm h^{(k)}-\delta\bm e_j.
\end{align}
The corresponding candidate errors are
\begin{align}
 E_j^{(k,+)}&=\norm{\bm y-\bm A(\bm h^{(k)}+\delta\bm e_j)}^2,\\
 E_j^{(k,-)}&=\norm{\bm y-\bm A(\bm h^{(k)}-\delta\bm e_j)}^2.
\end{align}
Let $s\in\{-\delta,+\delta\}$ denote a signed step. When all coefficients are active, the algorithm compares $2P$ candidates and selects an index $j^*$ and signed step $s^*$ with the smallest training candidate error:
\begin{equation}
 (j^*,s^*)\in\arg\min_{\substack{j\in\{1,\ldots,P\}\\s\in\{-\delta,+\delta\}}}
 \norm{\bm y-\bm A(\bm h^{(k)}+s\bm e_j)}^2.
\end{equation}
If the candidate is accepted under the stopping and step size rules, the coefficients are updated as
\begin{equation}
 \bm h^{(k+1)}=\bm h^{(k)}+s^*\bm e_{j^*}.
\end{equation}
All other coefficients remain unchanged. This process is repeated. To determine when to stop updating the coefficients, we use a separate validation set with $T_{\mathrm{va}}$ samples. Let $\bm A_{\mathrm{va}}\in\R^{T_{\mathrm{va}}\times P}$ be its lagged design and $\bm y_{\mathrm{va}}\in\R^{T_{\mathrm{va}}\times1}$ its measured response. For this simplified single design derivation, the validation error after iteration $k$ is
\begin{equation}
 E_{\mathrm{va}}^{(k)}=\norm{\bm y_{\mathrm{va}}-\bm A_{\mathrm{va}}\bm h^{(k)}}^2.
\end{equation}
Training error determines which candidate to select, whereas validation error helps determine whether further updates are useful and which fitted kernel to retain. In particular, starting from zero and stopping early tends to produce sparse coefficients. Eelbrain also supports selective stopping of predictor groups and a temporal basis for smoothing kernels \citep{brodbeck2023eelbrain}. The detailed stopping rules are discussed in Section~\ref{sec:eelbrain}.

A straightforward implementation of the candidate errors above computes a new full prediction for each of the $2P$ candidates. Each matrix--vector product requires $O(TP)$ operations. One candidate search would therefore require $O(2P\cdot TP)=O(TP^2)$ operations. This is the cost of direct recomputation, not the cost of Eelbrain's optimized residual-based implementation.

Ridge regression and boosting make different regularization choices. In the simulation of \citet{brodbeck2023eelbrain} (Figure~9), ridge regression recovered the main TRF features but also produced additional small nonzero coefficients. Boosting produced a sparser estimate while reducing the magnitude of some true peaks. In a systematic comparison, \citet{kulasingham2022algorithms} found broadly comparable component estimation, with ridge regression giving slightly better prediction on real MEG data but more spurious TRF activity. Thus, neither method is consistently preferable across all evaluation criteria and datasets. Our aim is to accelerate boosting while preserving its characteristic estimation and regularization behavior.

\subsection{Computational challenges in Eelbrain}
Eelbrain is an open-source Python toolkit for time-continuous EEG and MEG analysis \citep{brodbeck2023eelbrain}. It supports multidimensional neural and predictor data, boosting-based TRF estimation, cross-validated model comparison, and group-level statistical analysis. These facilities allow researchers to compare several hypotheses about neural processing within a common analysis framework.

Consider a source-space MEG analysis with 140,756 samples at 50 Hz, 3,801 source vertices in the cortical regions selected by Eelbrain's ftp parcellation, 20 predictor channels and 25 lags per channel. Each vertex requires $P=20\times25=500$ TRF coefficients. To select a stopping point using data not used to choose coefficient updates, part of the recording is reserved for validation. A separate test partition is used to measure predictive performance. In a four-partition configuration, each of four partitions serves once as the test set. For each test choice, each of the three remaining partitions serves once as validation while the other two are used for training. This yields $4\times3=12$ fits per vertex, or $3,801\times12=45,612$ boosting fits for one predictor set and participant. Additional models and participants multiply this workload.

Eelbrain avoids the naive $O(TP^2)$ computation described above by maintaining the residual $\bm r=\bm y-\bm A\bm h$. Since a candidate changes only coefficient $j$, it changes the prediction by a scaled version of column $\bm a_j$ of $\bm A$. The candidate error is therefore
\begin{equation}
 E_j^\pm=\norm{\bm r\mp\delta\bm a_j}^2.
\end{equation}
Each candidate requires a sum over $T$ samples, rather than a full matrix--vector multiplication. Evaluating $2P$ candidates thus costs $O(TP)$ per search. Section~\ref{sec:general} derives this result in detail. Eelbrain implements this computation in Cython and supports parallel fitting, but repeatedly scanning long time series for thousands of separate fits remains expensive.

In our source-space benchmark, conventional single-threaded Cython fitting took an average of 9.75 seconds per vertex across 64 vertices selected at evenly spaced indices. This gives a fitting time of approximately 10.3 hours for the 3,801 vertices in the selected regions, excluding data preparation and held-out fit evaluation. Section~\ref{sec:results} compares this workload with the Gram matrix-based implementation under the same single-thread setting.

\subsection{Gram matrix acceleration}
A Gram matrix represents the pairwise inner products of a set of vectors. For $P$ real-valued vectors $\bm a_1,\ldots,\bm a_P\in\R^{T\times1}$ arranged as columns of a matrix $\bm A$, the Gram matrix is $\bm G=\bm A^\top\bm A\in\R^{P\times P}$, with entries $G_{ij}=\bm a_i^\top\bm a_j$. Each diagonal entry measures the squared length of one vector, while an off-diagonal entry measures the inner product of two different vectors. Gram matrices are used in least-squares and ridge regression to represent predictor cross-products \citep{hoerl1970ridge}, and in kernel methods to represent inner products in a feature space \citep{hofmann2008kernel}. Related covariance-update techniques in coordinate descent reuse predictor cross-products to reduce repeated computations \citep{friedman2010regularization}.

We apply this principle to boosting-based TRF estimation. Within a fitting partition, the lagged predictors remain fixed while the coefficients and residual change. Therefore, inner products between lagged predictors can be calculated before the boosting iterations begin. For squared L2 error, the inner products between the predictors and the current residual can then be updated using the precomputed matrix whenever one coefficient changes. Consequently, candidate errors and residual statistics can be computed without scanning the original time series in each iteration. Moreover, the predictor-dependent matrices can be shared across neural response locations that use the same predictors and partition.

In this paper, we derive the Gram matrix formulation starting from the squared prediction error and show how the per-iteration cost is reduced from $O(TP)$ to $O(P)$ (Section~\ref{sec:general}). We then extend the formulation to Eelbrain's segment-specific padding, training and validation updates, and stopping rules (Section~\ref{sec:eelbrain}). The resulting method is applicable to squared L2 error, and the same quadratic expansion does not apply directly to L1 error.

\section{Gram Matrix Formulation of L2 Boosting}\label{sec:general}
\subsection{From a single predictor to a lagged design matrix}
We first consider one uninterrupted interval of a recording, such as a single story or trial, with one predictor and one scalar neural response. We call such an interval a segment. In this section, the entire segment is treated as a single fitting interval without separate training or validation partitions. All quantities are assumed to have been aligned and preprocessed. There is no intercept in the following derivation; centering or other intercept handling is performed before fitting as appropriate.

Let $T$ denote the number of samples, indexed from 0 to $T-1$. Let $x(t)$ denote the scalar predictor value at sample $t$ and $y(t)$ the measured MEG signal at the same sample at one source vertex. Collecting all samples gives the predictor vector $\bm x$ and neural response vector $\bm y$, both of dimension $T\times1$:
\begin{equation}
 \bm x=\begin{bmatrix}x(0)\\x(1)\\\vdots\\x(T-1)\end{bmatrix}\in\R^{T\times1},\qquad
 \bm y=\begin{bmatrix}y(0)\\y(1)\\\vdots\\y(T-1)\end{bmatrix}\in\R^{T\times1}.
\end{equation}
For clarity, consider $L$ nonnegative lags $0,1,\ldots,L-1$ and zero padding outside the segment. Let $\bm A\in\R^{T\times L}$ denote the lagged design matrix and $\bm h\in\R^{L\times1}$ the vector of unknown TRF coefficients, with one entry per lag. Define the lagged matrix by $A_{t+1,\ell+1}=x(t-\ell)$ when $0\leq t-\ell<T$, and zero otherwise. For example, with $T=5$ and $L=3$, the matrix and coefficient vector are
\begin{equation}
 \underbrace{\bm A}_{5\times3}=\begin{bmatrix}
 x(0)&0&0\\x(1)&x(0)&0\\x(2)&x(1)&x(0)\\x(3)&x(2)&x(1)\\x(4)&x(3)&x(2)
 \end{bmatrix},\quad
 \underbrace{\bm h}_{3\times1}=\begin{bmatrix}h(0)\\h(1)\\h(2)\end{bmatrix}.
\end{equation}
The row corresponding to sample $t=3$, for example, produces the prediction $\hat y(3)=x(3)h(0)+x(2)h(1)+x(1)h(2)$. Let $\hat{\bm y}=[\hat y(0),\ldots,\hat y(T-1)]^\top\in\R^{T\times1}$ denote the vector of predicted neural responses. The convolution in Eq.~\eqref{eq:singletrf} can then be written as a matrix product,
\begin{equation}
 \underbrace{\hat{\bm y}}_{T\times1}=\underbrace{\bm A}_{T\times L}\underbrace{\bm h}_{L\times1}.
\end{equation}
For $D$ predictor channels with $L$ lags each, concatenate the individual lag matrices horizontally and stack the corresponding coefficients vertically:
\begin{equation}
 \bm A=[\bm A_1\;\cdots\;\bm A_D]\in\R^{T\times P},\quad
 \bm h=\begin{bmatrix}\bm h_1\\\vdots\\\bm h_D\end{bmatrix}\in\R^{P\times1},\qquad P=DL.
\end{equation}
When lag windows differ across predictors, $P=\sum_d|\mathcal L_d|$ instead. We use a single index $j\in\{1,\ldots,P\}$ to identify a predictor--lag pair.

The $j$th column of $\bm A$ is denoted $\bm a_j\in\R^{T\times1}$. Consequently,
\begin{equation}
 \hat{\bm y}=\bm A\bm h=\sum_{j=1}^{P}h_j\bm a_j.
\end{equation}
A coefficient update therefore changes the predicted response by a scaled copy of one column of the design matrix.

\subsection{Conventional boosting: a naive implementation}
Let $\bm r\in\R^{T\times1}$ denote the residual, which is the measured response minus the predicted response, and let $E(\bm h)\in\R$ denote the squared L2 error, namely the sum of squared residuals. We define
\begin{align}
 \bm r&=\bm y-\bm A\bm h\in\R^{T\times1},\\
 E(\bm h)&=\norm{\bm r}^2=\sum_{t=0}^{T-1}r_t^2.
\end{align}
We use the sum of squared errors rather than its mean, since dividing by a fixed positive number of samples does not change the ordering of candidates.

Boosting starts with $\bm h=\bm 0$. Let $\delta>0$ be the step size, and let $\bm e_j\in\R^{P\times1}$ be a unit vector with its $j$th entry equal to one and all other entries equal to zero. For example, for $P=3$, $\bm e_2=[0,1,0]^\top$ changes only the second coefficient when added to a coefficient vector. At a given iteration, two possible changes are considered for every active coefficient:
\begin{equation}
 \bm h_j^+=\bm h+\delta\bm e_j,\qquad \bm h_j^-=\bm h-\delta\bm e_j.
\end{equation}
For simplicity, assume all $P$ coefficients are active. Each candidate has error
\begin{equation}
 E_j^\pm=\norm{\bm y-\bm A(\bm h\pm\delta\bm e_j)}^2.
\end{equation}
The candidate with the smallest error is selected. In the simplified algorithm, if an update is accepted, $\bm h\leftarrow\bm h+s\bm e_j$, where $s$ equals $+\delta$ or $-\delta$. The procedure repeats until a stopping condition is met. Eelbrain's additional stopping rules are discussed later.

A naive implementation recomputes the full matrix--vector product for every candidate. Each product requires $O(TP)$ operations. Since there are $2P$ candidates, the cost of one complete search is
\begin{equation}
 O(2P\cdot TP)=O(TP^2).
\end{equation}
This is a conceptual starting point, not the implementation used by the conventional Eelbrain solver.

\subsection{Residual-based candidate evaluation}
The full prediction does not need to be recomputed for each candidate. Since $\bm A\bm e_j=\bm a_j$,
\begin{align}
 \bm A(\bm h\pm\delta\bm e_j)&=\bm A\bm h\pm\delta\bm a_j,\\
 \bm y-\bm A(\bm h\pm\delta\bm e_j)&=\bm y-(\bm A\bm h\pm\delta\bm A\bm e_j)\\
 &=\bm y-\bm A\bm h\mp\delta\bm A\bm e_j\\
 &=(\bm y-\bm A\bm h)\mp\delta\bm a_j\\
 &=\bm r\mp\delta\bm a_j.
\end{align}
Therefore,
\begin{equation}\label{eq:residualcandidate}
 E_j^\pm=\norm{\bm r\mp\delta\bm a_j}^2
 =\sum_{t=0}^{T-1}(r_t\mp\delta A_{t+1,j})^2.
\end{equation}
Each candidate now requires $O(T)$ operations, giving $O(TP)$ for the full candidate search. After accepting a signed step $s$, the residual is updated as
\begin{equation}\label{eq:rupdate}
 \bm r' = \bm r-s\bm a_j.
\end{equation}
This additional update costs $O(T)$. The overall iteration cost remains $O(TP)$. This residual-based computation is the starting point for the Gram formulation and corresponds to the basic candidate-search principle of Eelbrain's existing solver.

\subsection{Gram matrix formulation}
The residual-based calculation still visits all $T$ samples for each candidate. To see which parts of this calculation can be reused, we start from the original regression model, $\hat{\bm y}=\bm A\bm h$, and expand its squared L2 error. Recall that $\bm y\in\R^{T\times1}$, $\bm A\in\R^{T\times P}$ and $\bm h\in\R^{P\times1}$. The squared error is a scalar:
\begin{align}
 E(\bm h)&=\norm{\bm y-\bm A\bm h}^2\\
 &=(\bm y-\bm A\bm h)^\top(\bm y-\bm A\bm h)\\
 &=(\bm y^\top-\bm h^\top\bm A^\top)(\bm y-\bm A\bm h)\\
 &=\bm y^\top\bm y-\bm y^\top\bm A\bm h
 -\bm h^\top\bm A^\top\bm y+\bm h^\top\bm A^\top\bm A\bm h\\
 &=\bm y^\top\bm y-2\bm h^\top\bm A^\top\bm y
 +\bm h^\top\bm A^\top\bm A\bm h.
\end{align}
The two middle terms are equal because $\bm y^\top\bm A\bm h$ is a scalar and equals its transpose $\bm h^\top\bm A^\top\bm y$. Importantly, three expressions in the last line depend only on the data, not on the current coefficients. Define the response energy $c$, the predictor--response cross-product vector $\bm b$, and the predictor Gram matrix $\bm G$ as
\begin{align}
 c&=\underbrace{\bm y^\top}_{1\times T}\underbrace{\bm y}_{T\times1}\in\R,\\
 \bm b&=\underbrace{\bm A^\top}_{P\times T}\underbrace{\bm y}_{T\times1}\in\R^{P\times1},\\
 \bm G&=\underbrace{\bm A^\top}_{P\times T}\underbrace{\bm A}_{T\times P}\in\R^{P\times P}.
\end{align}
The scalar $c$ is the sum of squared measured response samples. Element $b_j=\bm a_j^\top\bm y$ is the inner product between the $j$th lagged predictor and the measured response. The entries of $\bm G$ are
\begin{equation}
 G_{ij}=\bm a_i^\top\bm a_j=\sum_{t=0}^{T-1} A_{t+1,i}A_{t+1,j}.
\end{equation}
In particular, $G_{jj}=\norm{\bm a_j}^2$. The matrix is symmetric and positive semidefinite. Unlike $c$ and $\bm b$, it depends only on the predictors, not on the neural response. Substituting the three quantities into the error gives
\begin{equation}\label{eq:quadratic}
 \boxed{E(\bm h)=c-2\bm h^\top\bm b+\bm h^\top\bm G\bm h.}
\end{equation}
This expression no longer explicitly involves the $T$ samples. However, evaluating the quadratic term from scratch still requires $O(P^2)$ operations for each candidate. We can avoid this by using the fact that boosting changes only one coefficient at a time.

Let $s\in\{-\delta,+\delta\}$ be a signed candidate step at coefficient $j$, and let $\bm e_j$ be the corresponding unit vector. Substituting the candidate coefficient vector $\bm h+s\bm e_j$ into Eq.~\eqref{eq:quadratic} gives
\begin{align}
 E_j(s)&=c-2(\bm h+s\bm e_j)^\top\bm b
 +(\bm h+s\bm e_j)^\top\bm G(\bm h+s\bm e_j)\\
 &=c-2\bm h^\top\bm b-2s\bm e_j^\top\bm b
 +\bm h^\top\bm G\bm h\\
 &\quad+s\bm h^\top\bm G\bm e_j+s\bm e_j^\top\bm G\bm h
 +s^2\bm e_j^\top\bm G\bm e_j\\
 &=\underbrace{c-2\bm h^\top\bm b+\bm h^\top\bm G\bm h}_{E(\bm h)}
 -2s\bm e_j^\top\bm b+2s\bm e_j^\top\bm G\bm h+s^2 G_{jj}\\
 &=E(\bm h)-2s\bm e_j^\top(\bm b-\bm G\bm h)+s^2G_{jj}.
\end{align}
We used the symmetry of $\bm G$ to combine the two mixed quadratic terms. Since the current coefficients appear in $\bm b-\bm G\bm h$, define a vector $\bm q\in\R^{P\times1}$ as
\begin{align}
 \bm q&=\bm b-\bm G\bm h\\
 &=\bm A^\top\bm y-\bm A^\top\bm A\bm h\\
 &=\bm A^\top(\bm y-\bm A\bm h)\\
 &=\bm A^\top\bm r.
\end{align}
Thus $\bm q$ is the vector of predictor--residual cross-products, and $q_j=\bm e_j^\top\bm q=\bm a_j^\top\bm r$. These are unnormalized inner products, not Pearson correlation coefficients. Let $E=E(\bm h)=\bm r^\top\bm r$ denote the current error. The candidate error is now
\begin{equation}
 E_j(s)=E-2s q_j+s^2G_{jj}.
\end{equation}
For the two candidate directions, this becomes
\begin{equation}\boxed{ E_j^\pm=E\mp2\delta q_j+\delta^2G_{jj}. }\label{eq:gramcandidate}\end{equation}
The same result follows directly from the residual-based candidate error in Eq.~\eqref{eq:residualcandidate}:
\begin{align}
 E_j(s)&=(\bm r-s\bm a_j)^\top(\bm r-s\bm a_j)\\
 &=\bm r^\top\bm r-s\bm r^\top\bm a_j-s\bm a_j^\top\bm r+s^2\bm a_j^\top\bm a_j\\
 &=E-2s q_j+s^2G_{jj}.
\end{align}
Given $E$, $\bm q$ and $\bm G$, each candidate can be evaluated in $O(1)$ time. A complete search over $2P$ candidates costs $O(P)$. Yet $E$ and $\bm q$ depend on the current coefficients. If $\bm q$ were recomputed as $\bm A^\top\bm r$ after every update, the cost would return to $O(TP)$. If it were recomputed as $\bm b-\bm G\bm h$, the cost would generally be $O(P^2)$. The next subsection derives incremental updates that avoid both computations.

\subsection{Incremental updates of residual cross-products}
Suppose the selected update is at coefficient $j$ with signed step $s\in\{-\delta,+\delta\}$. The new coefficients are $\bm h'=\bm h+s\bm e_j$. From Eq.~\eqref{eq:rupdate}, the new residual is $\bm r'=\bm r-s\bm a_j$. The new cross-product vector is
\begin{align}
 \bm q'&=\bm A^\top\bm r'\\
 &=\bm A^\top(\bm r-s\bm a_j)\\
 &=\bm A^\top\bm r-s\bm A^\top\bm a_j\\
 &=\bm q-s\bm A^\top\bm A\bm e_j\\
 &=\bm q-s\bm G\bm e_j.
\end{align}
Multiplication by $\bm e_j$ selects the $j$th column of $\bm G$. Hence,
\begin{equation}\boxed{\bm q'=\bm q-s\bm G_{:,j}.}\label{eq:qupdate}\end{equation}
Element by element, $q_i'=q_i-sG_{ij}$ for $i=1,\ldots,P$. This update requires $O(P)$ operations and does not involve $T$.

The residual error can also be updated without constructing $\bm r'$:
\begin{align}
 E'&=(\bm r-s\bm a_j)^\top(\bm r-s\bm a_j)\\
 &=E-2s\bm a_j^\top\bm r+s^2\bm a_j^\top\bm a_j\\
 &=E-2s q_j+s^2G_{jj}.
\end{align}
Thus,
\begin{equation}\boxed{E'=E-2s q_j+s^2G_{jj}.}\label{eq:eupdate}\end{equation}
The value $q_j$ in Eq.~\eqref{eq:eupdate} must be taken \emph{before} updating $\bm q$ in Eq.~\eqref{eq:qupdate}. This is important in an in-place implementation.

The initial coefficient vector is zero, so $\bm r_0=\bm y$. Therefore the initial quantities are
\begin{equation}
 \bm G=\bm A^\top\bm A,\qquad \bm q_0=\bm A^\top\bm y,\qquad E_0=\bm y^\top\bm y,\qquad \bm h_0=\bm 0.
\end{equation}
The same incremental cross-product update can also be derived from the quadratic formulation. Since $\bm b$ and $\bm G$ are fixed,
\begin{align}
 \bm q'&=\bm b-\bm G\bm h'\\
 &=\bm b-\bm G(\bm h+s\bm e_j)\\
 &=(\bm b-\bm G\bm h)-s\bm G\bm e_j\\
 &=\bm q-s\bm G_{:,j}.
\end{align}
Together, Eqs.~\eqref{eq:gramcandidate}, \eqref{eq:qupdate} and \eqref{eq:eupdate} remove both repeated time-series operations and repeated dense quadratic evaluations from the fitting loop.

\paragraph{A numerical example.}
Consider $T=4$, a single predictor with two lags ($P=2$), and $\delta=0.1$:
\begin{equation}
 \bm x=\begin{bmatrix}1\\2\\0\\1\end{bmatrix},\quad
 \bm y=\begin{bmatrix}0\\1\\2\\0\end{bmatrix},\quad
 \bm A=\begin{bmatrix}1&0\\2&1\\0&2\\1&0\end{bmatrix}.
\end{equation}
Starting from $\bm h_0=\bm0$, we obtain
\begin{equation}
 \bm G=\begin{bmatrix}6&2\\2&5\end{bmatrix},\quad
 \bm q_0=\begin{bmatrix}2\\5\end{bmatrix},\quad E_0=5.
\end{equation}
Equation~\eqref{eq:gramcandidate} gives $E_1^+=4.66$, $E_1^-=5.46$, $E_2^+=4.05$, and $E_2^-=6.05$. The best candidate increases the second coefficient by 0.1. Equations~\eqref{eq:qupdate} and \eqref{eq:eupdate} give
\begin{equation}
 \bm h'=\begin{bmatrix}0\\0.1\end{bmatrix},\quad
 \bm q'=\begin{bmatrix}2\\5\end{bmatrix}-0.1\begin{bmatrix}2\\5\end{bmatrix}=\begin{bmatrix}1.8\\4.5\end{bmatrix},\quad E'=4.05.
\end{equation}
Direct calculation gives $\bm r'=[0,0.9,1.8,0]^\top$ and $\norm{\bm r'}^2=0.81+3.24=4.05$, confirming the update. The example is intentionally unnormalized and serves only to illustrate the algebra.

\paragraph{Algorithm summary.}
\begin{enumerate}
 \item Construct the lagged design matrix and initialize $\bm h$, $\bm G$, $\bm q$ and $E$.
 \item For every active coefficient $j$, compute both candidate errors using Eq.~\eqref{eq:gramcandidate}.
 \item Select the candidate with minimum training error using the reference tie-breaking order.
 \item If the step is accepted, update $E$ using the old $q_j$, update $\bm q$ using the corresponding Gram column, and update $h_j$ by $s$.
 \item Apply the required step size, validation and stopping rules. If fitting continues, return to step 2.
\end{enumerate}
In exact arithmetic the candidate scores and residual statistics are identical to direct evaluation with the same design, by induction from the zero initialization. The equivalence of the complete algorithm also requires identical candidate order, acceptance and stopping rules. In floating-point arithmetic, different summation orders can affect decisions for nearly equal candidates.

\subsection{Computational complexity}
Let $K$ denote the number of candidate-search iterations. For a single response and one split, the naive implementation requires $O(KTP^2)$ operations. Residual-based boosting requires $O(KTP)$ operations. The Gram method requires $O(TP^2)$ operations to form $\bm G$ with a dense matrix product, $O(TP)$ to form the initial cross-products, and $O(T)$ to compute the initial response error. Each subsequent search costs $O(P)$, each cross-product update costs $O(P)$, and each error update costs $O(1)$. The overall dense Gram fitting cost is therefore
\begin{equation}
 O(TP^2+TP+KP).
\end{equation}
The construction of the explicit design adds $O(TP)$ work and storage. The distinction between setup and iteration complexity is essential: the Gram method removes dependence on $T$ from the iterative fitting loop, not from the complete computation. 
The comparsion of different method is summaried in Table~\ref{tab:cc}.

\begin{table}[htbp]
 \centering\small
 \caption{Complexity for a single response and split. Setup includes an explicitly constructed design matrix; the original solver can access shifted predictors implicitly. Costs omit input/output and preprocessing.}
 \begin{tabular}{@{}lccc@{}}
 \toprule
 Method & Setup & Per search/update & Total fitting\\
 \midrule
 Naive dense recomputation & $O(TP)$ & $O(TP^2)$ & $O(TP+KTP^2)$\\
 Residual-based (implicit design) & $O(T)$ & $O(TP)$ & $O(T+KTP)$\\
 Dense Gram & $O(TP^2+TP)$ & $O(P)$ & $O(TP^2+TP+KP)$\\
 \bottomrule
 \end{tabular}
 \label{tab:cc}
\end{table}
The Gram method stores $O(P^2)$ predictor statistics instead of relying only on shifted time series. When $P$ is large or few updates are required, precomputation may outweigh the savings in the loop. Actual speed also depends on matrix multiplication efficiency, memory access and parallel execution.

\subsection{Sharing Gram matrices across neural responses}
So far we have considered one MEG vertex. Let $V$ denote the number of scalar neural targets. All targets are measured on the same time grid and use the same predictors and split. Their observed responses can be arranged as
\begin{equation}
 \bm Y=[\bm y_1\;\cdots\;\bm y_V]\in\R^{T\times V}.
\end{equation}
The coefficients form a matrix $\bm H\in\R^{P\times V}$, with a separate coefficient vector for each target. The predictions are $\hat{\bm Y}=\bm A\bm H$. Each target is fitted independently, although the predictor statistics are shared. The common Gram matrix and target-specific initial cross-products are
\begin{equation}
 \underbrace{\bm G}_{P\times P}=\underbrace{\bm A^\top}_{P\times T}\underbrace{\bm A}_{T\times P},\qquad
 \underbrace{\bm B}_{P\times V}=\underbrace{\bm A^\top}_{P\times T}\underbrace{\bm Y}_{T\times V}.
\end{equation}
The initial residual cross-products for target $v$ are $\bm q_v=\bm B_{:,v}$, and $E_v=\norm{\bm y_v}^2$. The Gram matrix is identical for all targets because it depends only on $\bm A$. It can therefore be computed once per split, while the response cross-products can be computed in a batch with matrix multiplication. For $K_v$ iterations at target $v$, the fitting cost is
\begin{equation}
 O\left(TP^2+TPV+P\sum_{v=1}^{V}K_v\right).
\end{equation}
The corresponding residual-based cost is $O(TP\sum_v K_v)$, ignoring common setup. If each target uses approximately $K$ iterations, the costs become $O(TP^2+TPV+KPV)$ and $O(KTPV)$, respectively. These expressions explain why sharing the Gram matrix is particularly useful for many neural targets, without implying a universal speedup. If targets have different masks or designs, statistics can only be shared within groups that use the same design.

\section{Adapting Gram-Based Boosting to Eelbrain}\label{sec:eelbrain}
\subsection{Training, validation, and test partitions}
The derivation in Section~\ref{sec:general} used one design matrix and did not distinguish training from validation. Eelbrain uses training data to select updates and validation data to control stopping. An optional separate test partition is used to evaluate the resulting TRFs. The four-partition example considered here is a particular configuration, not a requirement of the Gram method or a fixed setting of Eelbrain.

For four partitions and one outer test partition, each of the remaining three partitions can be used in turn for validation, leaving two for training. Table~\ref{tab:folds} illustrates the 12 fits. The four outer test partitions are each used once. The three inner kernels associated with one test partition are combined using Eelbrain's kernel aggregation procedure, including its handling of failed fits. The aggregated kernel predicts the response in the corresponding held-out test partition. The test response does not enter candidate selection or validation stopping. The acceleration retains the reference preprocessing and partitioning conventions; it does not introduce a new scheme for fold-wise normalization or filtering.
\begin{table}[htbp]
 \centering\small
 \caption{Four-partition example. Tr: training; Va: validation; Te: held-out test.}\label{tab:folds}
 \begin{tabular}{@{}ccccc@{}}\toprule
 Fit & Partition 1 & Partition 2 & Partition 3 & Partition 4\\\midrule
 1 & Te & Va & Tr & Tr\\2 & Te & Tr & Va & Tr\\3 & Te & Tr & Tr & Va\\\midrule
 4 & Va & Te & Tr & Tr\\5 & Tr & Te & Va & Tr\\6 & Tr & Te & Tr & Va\\\midrule
 7 & Va & Tr & Te & Tr\\8 & Tr & Va & Te & Tr\\9 & Tr & Tr & Te & Va\\\midrule
 10 & Va & Tr & Tr & Te\\11 & Tr & Va & Tr & Te\\12 & Tr & Tr & Va & Te\\\bottomrule
 \end{tabular}
\end{table}

\subsection{Segment boundaries and predictor padding}
Neural recordings may contain several separate stories, trials or intervals. A lagged predictor must not be constructed by shifting across a boundary at which the convolution is defined to restart. Eelbrain uses segment indices and a padding value for each predictor. The relevant boundaries depend on the operation performed by the solver \citep{brodbeck2023eelbrain}.

Let $[a,b)$ denote a segment with integer sample indices $a$ through $b-1$. Let $p_d$ denote the padding value of predictor $d$ after preprocessing. The design entry for destination sample $t\in[a,b)$ and coefficient $(d,\ell)$ is
\begin{equation}\label{eq:padding}
 A_{t,(d,\ell)}^{[a,b)}=
 \begin{cases}
 x_d(t-\ell), & a\leq t-\ell<b,\\
 p_d, & \text{otherwise}.
 \end{cases}
\end{equation}
The row indices in this expression refer to the original time grid; when a dense matrix is constructed, rows are concatenated in the specified segment order. The coefficient order must be the same in every matrix. Equation~\eqref{eq:padding} also applies to negative lags. The zero-padding case in Section~\ref{sec:general} is recovered by setting $p_d=0$.

To reproduce the operations of Eelbrain, we distinguish the segment lists used for candidate evaluation and residual updates. Candidate scores are evaluated on the training segments (`split\_train'), whereas accepted residual updates use `split\_train\_and\_validate'. As a result, the lagged values used at an edge of a training segment can differ between the two operations. If an adjacent training and validation interval belongs to one combined update segment, the update operation may see actual predictor samples where the candidate operation uses padding. Two matrices with the same training rows can therefore contain different predictor values.

For example, let $x=[2,4,1,3,5,6]^\top$, with zero padding and lags 0 and 1. Suppose samples 0--1 are validation and samples 2--5 are training, and that their union is a single update segment. The lag-1 value at the first training sample ($t=2$) is zero for a candidate constructed on training segment $[2,6)$ but equals $x(1)=4$ for a residual update on the combined segment $[0,6)$. Let $\bm A_c\in\R^{4\times2}$ denote the candidate design and $\bm A_u\in\R^{4\times2}$ the design used for updating training residuals. The two training designs are then
\begin{equation}
 \bm A_c=\begin{bmatrix}1&0\\3&1\\5&3\\6&5\end{bmatrix},\qquad
 \bm A_u=\begin{bmatrix}1&4\\3&1\\5&3\\6&5\end{bmatrix}.
\end{equation}
They differ in one entry even though they refer to exactly the same four neural response samples. This difference is not a new modeling assumption introduced by the Gram method. It is a consequence of reproducing the reference operations. The actual segment lists are obtained from Eelbrain, rather than inferred from this illustrative example.

\subsection{Candidate and update design matrices}
For one training--validation fit (one inner split), let $T_{\mathrm{tr}}$ and $T_{\mathrm{va}}$ denote the numbers of training and validation samples. Define three matrices:
\begin{align}
 \bm A_c&\in\R^{T_{\mathrm{tr}}\times P} &&\text{(candidate design on training segments)},\\
 \bm A_u&\in\R^{T_{\mathrm{tr}}\times P} &&\text{(update design restricted to training rows)},\\
 \bm A_v&\in\R^{T_{\mathrm{va}}\times P} &&\text{(update design restricted to validation rows)}.
\end{align}
First construct $\bm A_c$ using the training segments. Next construct the lagged design on the combined training-and-validation segments. Restrict its rows to the training and validation sample indices to obtain $\bm A_u$ and $\bm A_v$, respectively. Use the same row order when extracting $\bm y_{\mathrm{tr}}\in\R^{T_{\mathrm{tr}}\times1}$ and $\bm y_{\mathrm{va}}\in\R^{T_{\mathrm{va}}\times1}$.

The residuals maintained by the update operations are
\begin{align}
 \bm r_u&=\bm y_{\mathrm{tr}}-\bm A_u\bm h,\\
 \bm r_v&=\bm y_{\mathrm{va}}-\bm A_v\bm h.
\end{align}
Let $\bm a_{c,j}$, $\bm a_{u,j}$ and $\bm a_{v,j}$ denote column $j$ of their respective matrices. The reference candidate calculation tests the effect of $s\bm a_{c,j}$ on the current training residual, while applying the step changes that residual by $s\bm a_{u,j}$. In particular, the candidate score is
\begin{equation}\label{eq:separatecandidate}
 E_{c,j}(s)=\norm{\bm r_u-s\bm a_{c,j}}^2,
\end{equation}
and the actual training error after an accepted step is $\norm{\bm r_u-s\bm a_{u,j}}^2$. These two quantities need not be equal when the designs differ. It is important to preserve this distinction rather than replacing the three matrices with a single training Gram matrix.

\subsection{Partition-specific Gram statistics}
For each split, precompute the following predictor-only statistics:
\begin{align}
 \bm d_c&=\operatorname{diag}(\bm A_c^\top\bm A_c)\in\R^{P\times1},\\
 \bm G_{cu}&=\bm A_c^\top\bm A_u\in\R^{P\times P},\\
 \bm G_u&=\bm A_u^\top\bm A_u\in\R^{P\times P},\\
 \bm G_v&=\bm A_v^\top\bm A_v\in\R^{P\times P}.
\end{align}
The vector $\bm d_c$ contains the squared norms of the candidate columns. Only its diagonal is needed; the complete candidate Gram matrix need not be constructed. $\bm G_{cu}$ contains inner products between columns of two different designs and is generally not symmetric. It is a cross-product matrix, rather than a Gram matrix of one set of vectors. The matrices $\bm G_u$ and $\bm G_v$ are ordinary Gram matrices.

For a particular target, maintain three residual cross-product vectors and two scalar errors:
\begin{align}
 \bm q_c&=\bm A_c^\top\bm r_u\in\R^{P\times1},\quad
 \bm q_u=\bm A_u^\top\bm r_u\in\R^{P\times1},\\
 \bm q_v&=\bm A_v^\top\bm r_v\in\R^{P\times1},\\
 E_u&=\bm r_u^\top\bm r_u,\qquad E_v=\bm r_v^\top\bm r_v.
\end{align}
At zero initialization, the residuals equal the observed responses, giving
\begin{align}
 \bm q_{c,0}&=\bm A_c^\top\bm y_{\mathrm{tr}},\quad
 \bm q_{u,0}=\bm A_u^\top\bm y_{\mathrm{tr}},\quad
 \bm q_{v,0}=\bm A_v^\top\bm y_{\mathrm{va}},\\
 E_{u,0}&=\bm y_{\mathrm{tr}}^\top\bm y_{\mathrm{tr}},\qquad E_{v,0}=\bm y_{\mathrm{va}}^\top\bm y_{\mathrm{va}}.
\end{align}
Expanding Eq.~\eqref{eq:separatecandidate},
\begin{align}
 E_{c,j}(s)&=(\bm r_u-s\bm a_{c,j})^\top(\bm r_u-s\bm a_{c,j})\\
 &=\bm r_u^\top\bm r_u-2s\bm a_{c,j}^\top\bm r_u+s^2\bm a_{c,j}^\top\bm a_{c,j}\\
 &=E_u-2s q_{c,j}+s^2d_{c,j}.
\end{align}
For both candidate directions,
\begin{equation}\boxed{ E_{c,j}^{\pm}=E_u\mp2\delta q_{c,j}+\delta^2d_{c,j}. }\end{equation}
This gives the same candidate error as a direct squared-error calculation using $\bm A_c$ and the current training residual, up to floating-point effects.

\subsection{Incremental training and validation updates}
After selecting and accepting a signed step $s$ for coefficient $j$, the reference residual updates are
\begin{equation}
 \bm r_u'=\bm r_u-s\bm a_{u,j},\qquad \bm r_v'=\bm r_v-s\bm a_{v,j}.
\end{equation}
The candidate cross-product vector must use the training update column, even though its left factor is the candidate design:
\begin{align}
 \bm q_c'&=\bm A_c^\top\bm r_u'\\
 &=\bm A_c^\top(\bm r_u-s\bm a_{u,j})\\
 &=\bm q_c-s\bm A_c^\top\bm A_u\bm e_j\\
 &=\bm q_c-s(\bm G_{cu})_{:,j}.
\end{align}
The other two updates follow from the same expansion:
\begin{align}
 \bm q_u'&=\bm A_u^\top(\bm r_u-s\bm a_{u,j})=\bm q_u-s(\bm G_u)_{:,j},\\
 \bm q_v'&=\bm A_v^\top(\bm r_v-s\bm a_{v,j})=\bm q_v-s(\bm G_v)_{:,j}.
\end{align}
The scalar training and validation errors are updated as
\begin{align}
 E_u'&=(\bm r_u-s\bm a_{u,j})^\top(\bm r_u-s\bm a_{u,j})\\
 &=E_u-2s q_{u,j}+s^2G_{u,jj},\\
 E_v'&=(\bm r_v-s\bm a_{v,j})^\top(\bm r_v-s\bm a_{v,j})\\
 &=E_v-2s q_{v,j}+s^2G_{v,jj}.
\end{align}
Combining these results gives the complete incremental state update:
\begin{equation}\boxed{\begin{aligned}
 E_u'&=E_u-2s q_{u,j}+s^2G_{u,jj},\\
 E_v'&=E_v-2s q_{v,j}+s^2G_{v,jj},\\
 \bm q_c'&=\bm q_c-s(\bm G_{cu})_{:,j},\\
 \bm q_u'&=\bm q_u-s(\bm G_u)_{:,j},\\
 \bm q_v'&=\bm q_v-s(\bm G_v)_{:,j},\\
 h_j'&=h_j+s.
\end{aligned}}\label{eq:fullupdate}\end{equation}
The scalar errors are computed using the cross-products before the update. The candidate score is kept separately from $E_u'$ where required by the reference stopping and acceptance logic. All vector updates require $O(P)$ operations, and all scalar updates require $O(1)$ operations. The time dimension has again been removed from the iteration loop. If $\bm A_c=\bm A_u$, then $\bm G_{cu}=\bm G_u$, $\bm q_c=\bm q_u$, and the training part reduces to the formulation in Section~\ref{sec:general}.

\subsection{Early stopping, step size, and rollback}
The Gram formulation computes candidate scores and residual states, it does not determine the stopping policy. Eelbrain evaluates validation error during fitting and can use selective stopping, which disables a predictor group when the corresponding validation behavior meets the stopping criterion. The reference also allows step size reduction down to a specified minimum and uses history to recover the selected kernel \citep{brodbeck2023eelbrain}. These procedures must retain the reference candidate ordering, active predictor groups, comparisons against stored errors, failure handling and stopping conditions. In particular, the actual residual sum of squares in Eq.~\eqref{eq:fullupdate} must not be substituted for a stored candidate score when the reference state machine uses that score.

A rollback can be expressed using the same equations. If the earlier accepted step was $s$ at coordinate $j$, undo it by applying $-s$ at that coordinate to the current state. For example,
\begin{equation}
 \bm q_c\leftarrow\bm q_c+s(\bm G_{cu})_{:,j},\qquad h_j\leftarrow h_j-s.
\end{equation}
The other cross-product vectors and errors are updated with Eq.~\eqref{eq:fullupdate} using signed step $-s$ and the current pre-rollback cross-products. Multiple rollbacks can be processed in reverse order. Alternatively, a selected coefficient vector can be stored when validation improves, provided this reproduces the reference history semantics. Algebraic reversibility does not by itself prove equivalence of the complete stopping implementation. This requires regression tests covering the reference state machine.

\subsection{Implementation and memory considerations}
Our implementation for the source-space MEG analysis constructs the three dense designs for each leaf split and precomputes the three square matrices and the candidate diagonal. For $V$ targets sharing the same split, it computes the response cross-products in chunks. For a chunk with $B$ targets, define $\bm Y_{\mathrm{tr}}\in\R^{T_{\mathrm{tr}}\times B}$ and $\bm Y_{\mathrm{va}}\in\R^{T_{\mathrm{va}}\times B}$. The initial cross-products are obtained by
\begin{equation}
 \bm B_c=\bm A_c^\top\bm Y_{\mathrm{tr}},\quad
 \bm B_u=\bm A_u^\top\bm Y_{\mathrm{tr}},\quad
 \bm B_v=\bm A_v^\top\bm Y_{\mathrm{va}},
\end{equation}
where each resulting matrix has dimension $P\times B$. Each target has its own coefficients, errors, active predictors and stopping history. The predictor-only statistics are reused, not the fitted coefficients. We use chunks of 256 targets for this workload.

A coefficient update accesses the $j$th column of each precomputed matrix. Storing the transposed matrices in row-contiguous memory permits the implementation to access this column as a contiguous row. The transpose of $\bm G_{cu}$ is particularly important because $\bm G_{cu}$ need not be symmetric. Table~\ref{tab:mapping} gives the correspondence between mathematical quantities and the identifiers in our dense implementation.

\begin{table}[htbp]
\centering\small
\caption{Mathematical quantities and corresponding identifiers in our implementation.}\label{tab:mapping}
\begin{tabular}{@{}ll@{}}\toprule
 Quantity & Identifier\\\midrule
 $\bm A_c$ & \texttt{candidate\_train}\\
 $\bm A_u$ & \texttt{update\_train}\\
 $\bm A_v$ & \texttt{update\_validate}\\
 $\bm d_c$ & \texttt{candidate\_diagonal}\\
 $\bm G_{cu}^{\top}$ & \texttt{candidate\_update\_rows}\\
 $\bm G_u^{\top}$ & \texttt{update\_gram\_rows}\\
 $\bm G_v^{\top}$ & \texttt{validation\_gram\_rows}\\
 $\bm q_c,\bm q_u,\bm q_v$ & \texttt{candidate\_q}, \texttt{update\_q}, \texttt{validation\_q}\\
 \bottomrule\end{tabular}
\end{table}

For a split with $N=T_{\mathrm{tr}}+T_{\mathrm{va}}$ training and validation samples, the three square matrices cost $O(NP^2)$ to construct using dense products and require $O(P^2)$ storage. Explicit design construction and storage require $O(NP)$, including constant factors for the separate matrices. Target-specific cross-products cost $O(NPV)$ across all chunks. Iterations cost $O(P\sum_v K_v)$, apart from stopping history operations, reversing a sequence of updates costs $O(P)$ per reversed update. For $F$ splits, these costs are summed over splits. Chunking limits target-specific intermediate storage to $O(PB)$ for cross-products and $O(NB)$ for response chunks, in addition to the stored response data, kernels, histories, design and Gram statistics. It does not reduce the quadratic cost of the Gram matrices themselves.

For example, three $500\times500$ FP64 matrices require $3\times500^2\times8=6,000,000$ bytes (approximately 5.72 MiB). An illustrative full-length $140,756\times500$ FP64 design requires 563,024,000 bytes (approximately 537 MiB). Actual design storage depends on the split and array copies. At much larger $P$, the quadratic storage of Gram matrices can become a limiting factor.

After fitting, kernel aggregation, basis conversion and held-out prediction follow the reference conventions. We also implement a separate vectorized evaluation procedure. That optimization uses batched prediction and metric calculations, but it is not a consequence of the Gram boosting equations. We distinguish solver fitting time from held-out evaluation time.

\section{Results}\label{sec:results}
We evaluate the Gram matrix-based implementation in three steps. First, we compare its fitted coefficients with those of the original Eelbrain solver. Although the two formulations compute the same candidate errors in exact arithmetic, different floating-point operations and stopping decisions could produce different fitted kernels. Second, we compare the fitting time for a single source vertex, where the cost of precomputing the Gram matrices cannot be shared. Third, we extend the analysis to all vertices in the selected cortical regions to examine how sharing these matrices affects fitting time.

\subsection{Experimental setup}
\paragraph{Data and predictors.}
The runtime benchmark uses continuous speech MEG data from the Appleseed analysis (\citet{ds007870}). We use participant sub-01 and all 11 stories, comprising 140,756 time samples after resampling to 50~Hz. The source estimates use an ico-4 source space, the fixed-orientation MNE inverse configuration fixed-6-MNE-0, and Eelbrain's ftp parcellation. 
This selection contains 3,801 source vertices, it does not cover the entire brain. 
The predictor set consists of eight gammatone channels, eight gammatone onset channels, phoneme and word onsets, and two predictors derived from the speech recognition LSTM layer: activation magnitude and change. 
The first 18 channels form the baseline, and the two model-derived channels extend it to 20 channels. The purpose of including the model-derived predictors here is to provide a realistic TRF fitting workload.

\paragraph{TRF estimation.}
Both solvers receive the same prepared DeconvolutionData arrays, including predictor and response values, basis smoothing, normalization, and split indices. We use squared L2 error, a 50~ms Hamming basis, a step size and minimum step size of $\delta=\delta_{\min}=0.005$, and selective stopping set to 1. The lag window is $[0,500)$~ms at 50~Hz, yielding 25 lags (0, 20, \ldots, 480~ms). Thus, each fit has $P=20\times25=500$ coefficients. We use four time partitions with a separate held-out test partition, as described in Section~\ref{sec:eelbrain}. Each outer test partition has three inner training--validation fits, giving 12 fits per vertex. Each fit uses approximately 70,000 training samples. Fitting all 3,801 selected vertices therefore requires $3,801\times12=45,612$ fits.

\paragraph{Implementations and timing.}
The reference is Eelbrain's original Cython boosting\_fit() routine, called once for each vertex and each training--validation split. The Gram matrix-based implementation uses the dense formulation described in Section~\ref{sec:eelbrain}, NumPy/OpenBLAS for matrix products, and Numba for the iterative updates. For the multi-vertex run, response cross-products are computed in chunks of 256 vertices. Both solvers use double-precision floating-point arithmetic. The principal timing comparison is single-threaded: OpenBLAS, OpenMP, MKL and Numba thread counts are set to one. The experiments run on a Windows 11 machine with an Intel Core i9-14900HX CPU (24 cores, 32 logical processors), 32~GB RAM, Python 3.15.2, NumPy 2.5.5 and Eelbrain version 0.1.dev6748.

We measure boosting fitting time, including all design-matrix construction and precomputation required by the Gram solver, but excluding common data loading, preprocessing, and held-out prediction and metric calculation. We do not include the cost of the separate vectorized evaluation procedure in the boosting speedup. For a single vertex, both solvers are timed directly on the first vertex using the same 12 splits. For the larger workload, Gram fitting is timed on all 3,801 selected vertices. The reference solver is timed on 64 vertices selected at evenly spaced indices across the same source space, yielding 768 reference fits. The average reference time per vertex is multiplied by 3,801 to estimate the time for the same full workload. This sampling reduces dependence on the runtime of one local cortical region. The sampled vertices require an average of 23.3 boosting steps per fit, compared with 24.2 over the complete Gram run. The reference times range from 5.3 to 30 seconds per vertex. The full reference runtime is therefore an extrapolation, rather than a direct measurement.

\subsection{Numerical agreement with conventional boosting}\label{sec:numerical_agreement}
The first question is whether changing the way candidate errors and residual cross-products are calculated changes the estimated TRFs. The original solver directly sums errors across the time samples, while the Gram solver uses precomputed matrix products and incremental updates. These calculations are mathematically equivalent for the specified residual and candidate operations, but their floating-point summation orders differ. Small numerical differences can also affect which candidate is chosen when two candidates have nearly equal errors.

We compare the final coefficient vectors before kernel aggregation for paired fits using the same vertex and the same training--validation split. Let $\bm h^{\mathrm{ref}}_{v,f}\in\R^{P\times1}$ and $\bm h^{\mathrm{gram}}_{v,f}\in\R^{P\times1}$ be the final coefficients for vertex $v$ and split $f$ from the original and Gram matrix-based solvers, respectively. The maximum absolute difference for one paired fit is
\begin{equation}
 d_{v,f}=\max_{1\leq j\leq P}
 \left|h^{\mathrm{ref}}_{v,f,j}-h^{\mathrm{gram}}_{v,f,j}\right|.
\end{equation}
Let $\mathcal C$ denote the set of paired fits and $\mathcal C_{\mathrm{ok}}\subseteq\mathcal C$ the subset not marked as failed by the reference solver. We calculate the fraction of coefficient arrays that are exactly equal and the largest absolute coefficient difference among the non-failed reference fits:
\begin{align}
 p_{\mathrm{equal}}&=\frac{1}{|\mathcal C|}\sum_{(v,f)\in\mathcal C}\mathbb{I}[d_{v,f}=0],\\
 d_{\max}&=\max_{(v,f)\in\mathcal C_{\mathrm{ok}}}d_{v,f},
\end{align}
where $\mathbb{I}[\cdot]$ is one if the condition is true and zero otherwise. Exact equality here means numerical equality of all coefficients, not a comparison of their underlying byte representations. We also compare the failed-fit flags for every paired fit. This is necessary because Eelbrain uses these flags when combining kernels for held-out prediction.

\begin{table}[htbp]
\centering\small
\caption{Numerical agreement between the original Cython and dense Gram solvers. Each paired fit corresponds to one vertex and one training--validation split. Exact equality is assessed over all pairs. The maximum coefficient difference is reported over non-failed reference fits. }
\label{tab:solver_agreement}
\begin{tabular}{@{}p{0.43\linewidth}rrrl@{}}
\toprule
Comparison & Pairs & Exact & Max. diff. & Flags \\
\midrule
LSTM (Current-word), 64 vertices & 768 & 750 & $1.73\times10^{-18}$ & All agree \\
LSTM (Current-word), first vertex & 12 & 12 & 0 & All agree \\
LSTM (Current-word), 32 vertices & 384 & 376 & $1.73\times10^{-18}$ & All agree \\
Baseline, first 8 vertices & 96 & 95 & $1.73\times10^{-18}$ & All agree \\
Baseline, 12 participants & 576 & 558 & $1.73\times10^{-18}$ & All agree \\
LSTM (Phoneme), 12 participants & 576 & 563 & $1.73\times10^{-18}$ & All agree \\
\midrule
All source-space comparisons & 2,412 & 2,354 & $1.73\times10^{-18}$ & All agree \\
\bottomrule
\end{tabular}
\end{table}

In the primary comparison of 64 evenly spaced vertices, 750 of the 768 paired coefficient arrays were exactly equal (97.7\%). Across the non-failed fits, the maximum absolute difference was $1.73\times10^{-18}$. The failure flags agreed for all 768 fits. For the single-vertex benchmark, all 12 pairs had identical coefficients and failure flags. Additional source-space checks cover the baseline and other model-derived predictors, including 12 participants. Table~\ref{tab:solver_agreement} summarizes these checks. Across all 2,412 recorded paired source-space fits, 2,354 coefficient arrays were exactly equal (97.6\%), and all failed-fit flags agreed.

To interpret the size of the difference, the normalized coefficients are updated in steps of 0.005 in these runs. The maximum observed difference is approximately $2^{-59}$, which is one unit of floating-point spacing near a coefficient magnitude of 0.01. This is consistent with double-precision rounding and is many orders of magnitude smaller than the boosting step size. A difference in an intermediate candidate selection can, in principle, be canceled by later updates or rollback. Consequently, equality of the final coefficients and failure flags does not establish that the complete sequence of intermediate updates is identical. The results establish close numerical agreement of the final fitted kernels in the tested configurations.

\subsection{Fitting time for a single vertex}\label{sec:single_vertex}
The Gram formulation eliminates repeated time-series computations during boosting, but it requires additional computations before the first iteration. A comparison on a single vertex makes this initial cost visible, since no other vertex can reuse the predictor-dependent matrices.

The results are shown in Table~\ref{tab:solver_runtime}.
For the first vertex, the original solver requires 7.7 seconds for the 12 training--validation fits. The Gram implementation requires 38.4 seconds, approximately five times longer. Of this time, 21.2 seconds are spent constructing the lagged design matrices and 16.8 seconds computing the Gram statistics. The response cross-products take 0.35 seconds and the boosting loop itself takes only 0.007 seconds. Thus, almost all of the fitting time is spent before boosting begins. The difference is not caused by slower boosting iterations, but by the additional setup required to avoid time-series computations during those iterations. For a small number of neural targets, the original solver can therefore be the faster choice.

\subsection{Fitting time across 3,801 source vertices}\label{sec:many_vertices}
In a source-space analysis, the predictors and partition boundaries are shared across many vertices. The Gram matrices depend only on the predictors and can therefore be constructed once per split, rather than once per vertex. The response cross-products, coefficients and stopping decisions remain specific to each vertex. This makes it possible to distribute the setup cost across thousands of fits.

\begin{table}[htbp]
\centering\small
\caption{Single-threaded boosting fitting time, including Gram precomputation. The single-vertex times and the complete Gram run are directly measured. The complete Cython time is extrapolated from 64 evenly spaced vertices. Average time per vertex for the complete Gram run includes its share of setup. The speedup is the reference time divided by the Gram time.}
\label{tab:solver_runtime}
\begin{tabular}{@{}lrrr@{}}
\toprule
Workload & Original Cython & Gram & Speedup \\
\midrule
1 vertex (12 fits) & 7.7 s & 38.4 s & $0.20\times$ \\
3,801 vertices (45,612 fits) & 10.3 h & 257.6 s & $144\times$  \\
Mean per vertex (large workload) & 9.75 s & 67.8 ms & $144\times$ \\
\bottomrule
\end{tabular}
\par\smallskip

\end{table}

Table~\ref{tab:solver_runtime} shows that fitting the 3,801 vertices with the Gram solver takes 257.6 seconds (4.3 minutes). The mean reference time of 9.75 seconds per sampled vertex gives 10.3 hours (37,060 seconds) for the same number of vertices. The speedup is therefore approximately $144\times$ under the single-threaded configuration. The average Gram fitting time, including the shared setup, is 67.8~ms per vertex. This value should not be confused with the 38.4 seconds required when a single vertex is fitted independently: the two quantities differ because the large run shares the same precomputation across vertices.

\begin{table}[htbp]
\centering\small
\caption{Breakdown of Gram fitting time for one vertex and for all 3,801 selected vertices. Design construction and Gram statistics are shared across vertices within each split. The reported components are rounded and exclude minor unlisted overhead, so their sum can differ slightly from the total.}
\label{tab:gram_timing_breakdown}
\begin{tabular}{@{}lrrr@{}}
\toprule
Stage & 1 vertex (s) & 3,801 vertices (s) & Share of large run \\
\midrule
Lagged design construction & 21.2 & 20.9 & 8.1\% \\
Gram statistics & 16.8 & 16.6 & 6.4\% \\
Response cross-products and copying & 0.35 & 198.1 & 76.9\% \\
Boosting iterations & 0.007 & 21.7 & 8.4\% \\
\midrule
Total fitting time & 38.4 & 257.6 & 100\% \\
\bottomrule
\end{tabular}
\end{table}

The timing breakdown in Table~\ref{tab:gram_timing_breakdown} explains the difference between the single-vertex and multi-vertex results. Design construction and the computation of Gram statistics take approximately 38 seconds in both runs. For 3,801 vertices, this setup accounts for only about 15\% of the total fitting time. Instead, response cross-products and associated copying account for about 77\%, while boosting iterations account for only about 8\%. The main computational cost has moved from repeated boosting iterations to the initial computation of target-specific statistics.

This behavior follows from the complexity analysis in Section~\ref{sec:general}. Let $F=12$ be the number of splits and let $K$ be the average number of boosting iterations per vertex and split. When the training and validation sample counts are of comparable order, the conventional solver requires approximately $O(FVKTP)$ operations for $V$ vertices. The dense Gram formulation instead requires $O(F(TP^2+TPV+KPV))$ operations. The $TP^2$ term is independent of $V$ within each split. Once this shared cost is distributed across many vertices, the work added by a new vertex consists primarily of the response cross-products and its own boosting iterations. Batched matrix multiplication also reduces the practical cost of calculating the cross-products. These operation counts do not specify an exact wall-clock speedup, since the implementations have different computational constants and memory-access patterns.

For illustration, a simple runtime model can be constructed from the large workload. Let $a=37.5$ seconds be its measured shared setup time (20.9 seconds for the design matrices and 16.6 seconds for the Gram statistics), $b_{\mathrm{ref}}=9.75$ seconds be the mean reference time per sampled vertex, and $b_{\mathrm{gram}}=(257.6-37.5)/3801\approx0.058$ seconds be the average remaining Gram time per vertex. Assuming these average costs remain constant as the number of vertices changes, the total fitting times are approximated by
\begin{align}
 t_{\mathrm{ref}}(V)&\approx b_{\mathrm{ref}}V,\\
 t_{\mathrm{gram}}(V)&\approx a+b_{\mathrm{gram}}V.
\end{align}
The two times are equal when
\begin{equation}
 V\approx\frac{a}{b_{\mathrm{ref}}-b_{\mathrm{gram}}}
 =\frac{37.5}{9.75-0.058}\approx3.9.
\end{equation}
This calculation suggests a crossover near four vertices for these average costs. It is an illustration, not a measured crossover: small batches have different cross-product efficiency, and runtime depends on which vertices are fitted. The actual threshold may change with the number of predictors, lag window, recording length, number of iterations, and implementation.

The peak memory use reported for the complete Gram run is 9.1~GB, including approximately 4.3~GB for the source response data. The additional design matrices and precomputed statistics therefore exchange memory and setup time for cheaper iterations. The reported speedup concerns boosting fitting only. It does not include the separate evaluation optimization or represent the speedup over Eelbrain's default multi-worker execution. Taken together, the numerical and timing comparisons show that sharing Gram statistics across a large number of neural targets can reduce fitting time substantially without introducing appreciable differences in the estimated coefficients for the tested L2 configuration.




\bibliographystyle{plainnat}
\bibliography{references}

\end{document}